\documentclass[letterpaper,journal]{IEEEtran}
\usepackage{amsmath,amsfonts}
\usepackage{array}
\usepackage[caption=false,font=normalsize,labelfont=sf,textfont=sf]{subfig}
\usepackage{textcomp}
\usepackage{stfloats}
\usepackage{url}
\usepackage{verbatim}
\usepackage{graphicx}
\usepackage{cite}
\usepackage{multirow}
\begin{document}

\title{An ANN-like Temporal Spiking Neural Network for Direct Learning With Sparse Firing and Reduced Operator Complexity}

\author{Qixuan Li,~\IEEEmembership{Member,~IEEE,}
and Lei Zhang,~\IEEEmembership{Senior~Member,~IEEE}
\thanks{Qixuan Li and Lei Zhang are with the Department of Electronic Systems Engineering, Faculty of Engineering and Applied Science, University of Regina, Regina, SK, Canada.}%
\thanks{Corresponding author: Qixuan Li (e-mail: li787@uregina.ca).}
\thanks{This work has been submitted to the IEEE for possible publication. Copyright may be transferred without notice, after which this version may no longer be accessible.}
}

\markboth{}{}

\IEEEpubid{}
\maketitle

\begin{abstract}
Artificial neural networks (ANNs) have achieved strong performance, but their dense multiply-and-accumulate operations, frequent memory access, and high-precision arithmetic limit efficiency on resource-constrained platforms. Spiking neural networks (SNNs) provide an event-driven alternative, and temporal coding can represent information with few spikes. However, direct training of multilayer temporal SNNs remains challenging because complex forward spike-time formulations can also complicate local derivative calculation in backpropagation. This paper proposes an ANN-like Temporal Spiking Neural Network (AT-SNN), a simplified temporal SNN model for direct learning with time-to-first-spike (TTFS) coding. Using a leaky integrate-and-fire (LIF) inspired membrane response, AT-SNN adopts a decay-crossing firing rule with a fixed threshold. In the transformed spike-time domain, this rule yields a denominator-free local response, enabling ANN-like weighted temporal propagation and simple local derivatives. Conditional firing converts each raw response into either a valid spike or a no-fire state, producing nonlinear temporal gating and input-dependent sparse activation. Compared with an ANN baseline under the same architecture, AT-SNN reduces active hidden neurons by 105.66 on average with only a 0.45 percentage-point test accuracy loss under a specific temporal input setting. Comparisons with representative fully connected temporal SNNs using TTFS coding on MNIST and Fashion-MNIST show competitive performance with a compact hidden-neuron budget. Formula-level operator analysis further indicates that AT-SNN requires fewer local arithmetic operations under the controlled dense-layer setting. Overall, AT-SNN provides a direct, sparse, and operator-efficient framework for temporal SNN learning.
\end{abstract}


\section{Introduction}
\IEEEPARstart{A}{rtificial} intelligence has achieved remarkable progress in recent years, particularly with the rapid development of large-scale neural network models. Artificial neural networks (ANNs) have become a dominant computational foundation for modern intelligent systems and have shown strong performance in computer vision, natural language processing, autonomous systems, and generative tasks~\cite{roumeliotis2023chatgpt}. However, the strong representation capability of ANNs is usually supported by dense multiply-and-accumulate operations, frequent memory access, and high-precision arithmetic~\cite{horowitz20141,schwartz2020green}. These requirements make ANN inference and training costly on resource-constrained and energy-limited platforms. Therefore, developing neural computing models with lower computational activity and more hardware-friendly operating principles remains an important direction for emerging computational intelligence.

Spiking neural networks (SNNs), often regarded as the third generation of neural networks~\cite{maass1997networks}, provide a promising alternative because they communicate through discrete spike events rather than continuous-valued activations. This event-driven operating principle allows neurons and synapses to participate in computation only when spike events occur, providing the potential to reduce communication cost, computational activity, and energy consumption. Such sparse event-driven computation is also closer to biological neural information processing. Among different SNN coding schemes, temporal coding is particularly attractive because information can be represented by spike timing rather than by a large number of repeated spikes~\cite{petro2019selection,van2001rate}. Therefore, temporal SNNs are promising for low-power neuromorphic computing and hardware-efficient intelligent systems.

Despite these advantages, the practical design of SNNs remains challenging~\cite{nunes2022spiking}. One important reason is that SNN neuron models are highly diverse, including non-leaky integrate-and-fire models~\cite{mostafa2017supervised}, leaky integrate-and-fire (LIF) models~\cite{rajakumari2022demonstration}, integrate-and-fire (IF) models~\cite{hu2023fast}, and spike response models (SRMs)~\cite{comsa2020temporal}. These models define different membrane-potential dynamics, spike-generation rules, and temporal responses to presynaptic spikes. Although more detailed neuronal dynamics can provide richer temporal behavior, they may also make the forward relationship between presynaptic and postsynaptic spike times difficult to express in a compact form. This issue is particularly important in multilayer temporal SNNs, where the output spike times of one layer become the input spike times of the next layer.

\IEEEpubidadjcol

The forward spike-time formulation also directly affects learning. Backpropagation (BP)~\cite{li2012brief}, which has been widely used in ANN training, provides an effective route for training multilayer models. Recent studies have shown that SNNs can also be trained by BP or BP-inspired methods through surrogate gradients~\cite{neftci2019surrogate}, or spike-time-based formulations~\cite{deng2022temporal}. For temporal SNNs, however, BP is closely tied to the forward spike-time response because the local derivatives must be derived from the spike-time relationship of each layer. Therefore, a complicated forward formulation can lead to more complicated backward computation.

Several BP-based temporal SNNs have demonstrated strong learning capability. For example, Mostafa's temporal coding framework maps spike times into a transformed domain and derives supervised learning rules for single-spike temporal SNNs~\cite{mostafa2017supervised}. Zhang et al. proposed a rectified linear postsynaptic potential function and a spike-timing-dependent BP algorithm for deep SNNs~\cite{zhang2021rectified}. These studies show that temporal SNNs can be effectively trained by BP when the spike-time relationship is properly formulated. At the same time, they also illustrate that the structure of the forward spike-time response directly affects the form of local derivative calculation. In Mostafa's formulation, the local response contains a weight-summation denominator. In Zhang et al.'s ReL-PSP formulation, the forward spike time is computed from a weighted sum of presynaptic spike times normalized by the sum of incoming weights, and the same denominator also appears in the local derivative terms. In addition, many SNN designs have shown that an overly complex forward formulation can make the corresponding error backpropagation calculation considerably more complicated~\cite{bacho2023exploring,comsa2020temporal,wu2021training}. One of the main motivations for developing SNNs is to reduce the heavy computational and resource burden associated with conventional ANN inference. Therefore, if an SNN model relies on an overly complicated neuronal formulation, its implementation complexity may weaken the original motivation of sparse and event-driven computation. This makes it important to simplify the mathematical formulation of SNN propagation while preserving effective learning capability.

Motivated by this objective, this paper proposes an ANN-like Temporal Spiking Neural Network (AT-SNN), a simplified temporal SNN model for direct BP with Time-to-First Spike (TTFS) coding~\cite{yu2023ttfs}. Following the transformed spike-time representation used in Mostafa's temporal coding framework~\cite{mostafa2017supervised}, AT-SNN adopts the $z$-domain as a common decay-based spike-time coordinate, while the main model design lies in reformulating the postsynaptic response and firing process. Based on a leaky integrate-and-fire (LIF) inspired membrane response, AT-SNN employs a decay-crossing firing rule with a fixed threshold instead of the conventional rise-to-threshold firing process. Under this rule, each valid presynaptic spike contributes to the postsynaptic membrane potential, and a valid output spike is generated only when the membrane potential decays from above and satisfies the firing condition. This behavior leads to a denominator-free local response in the $z$-domain, so that temporal propagation can be expressed as an ANN-like weighted summation with simple local derivative terms in training.

The proposed firing process further converts each raw response into either a valid output spike or a no-fire state. Therefore, AT-SNN is not a purely linear weighted mapping, although its local raw response has a weighted-summation form. The decay-crossing firing rule, firing condition, no-fire state, and input-dependent valid-spike set jointly provide nonlinear temporal gating and sparse hidden-neuron activation. This behavior is analogous to a ReLU-like temporal gate~\cite{han2023symmetric}, allowing hidden neurons to selectively participate in computation according to the input pattern. Layer-wise normalization is also introduced to stabilize multilayer temporal propagation, and direct backpropagation is performed in the transformed spike-time domain (z-domain). The proposed framework is evaluated through nonlinear representation verification, MNIST ablation studies, comparisons with an ANN baseline, and formula-level operator analysis. Its classification performance is further compared with representative fully connected temporal/TTFS SNNs on MNIST and Fashion-MNIST. The results show that AT-SNN can reduce hidden-neuron activity with only a small accuracy loss compared with an ANN baseline under a specific temporal input setting, achieve competitive accuracy with a compact hidden-neuron budget, and reduce local formula-level multiplication and addition/subtraction operations while removing division operations compared with Mostafa's closely related transformed spike-time temporal coding framework.

\section{AT-SNN algorithm}

\subsection{Inference}

AT-SNN adopts a single spike temporal coding scheme, also referred to as TTFS coding, to transform input values into spike-time representations. In this encoding scheme, a numerical input is converted into a spike train in which the input value is represented by the firing time of a spike rather than by the spike count or firing rate. Each input spike train contains at most one spike, so different input magnitudes are distinguished by their temporal positions. Following this single spike temporal representation, each neuron in AT-SNN is also constrained to generate at most one valid output spike during the processing of each input sample.

In addition, AT-SNN uses the LIF-inspired temporal neuron model. Unlike some spike-response-based temporal neuron models that use multiple exponential terms to describe the postsynaptic response, the proposed model represents the temporal response using a single decay-based term. This simplification allows the spike-time relationship between presynaptic and postsynaptic neurons to be expressed in a compact form, which is beneficial for both forward propagation and gradient-based learning. The temporal response of AT-SNN's neuron model is defined as

\begin{equation}
V_{NM}(t) = e^{-(t-t_i)/\tau_{syn}}
\label{eq:NeuronModel}
\end{equation}

\noindent where $V_{NM}(t)$ denotes the temporal variation of the membrane potential described by the neuron model, and $t_{i}$ is the arrival time of the input spike. The parameter $\tau_{syn}$ is the synaptic time constant, which controls the decay rate of the membrane response. In this work, $\tau_{syn}$ is initially set to 1 for simplicity.

Based on this single spike response, when a postsynaptic neuron receives spikes from $N$ presynaptic neurons, its membrane potential can be defined by combining the responses from all incoming spikes. According to \eqref{eq:NeuronModel}, the membrane potential of the $j$-th postsynaptic neuron is formulated by

\begin{equation}
V_{mem}^j(t) = \sum_{i=1}^{N}\theta(t-t_i)w_{i,j}e^{-(t-t_i)}
\label{eq:MembraneVoltage}
\end{equation}

\noindent where $w_{i,j}$ denotes the synaptic weight between the $i$-th presynaptic neuron and the $j$-th postsynaptic neuron. The function $\theta(\cdot)$ is used to determine whether the spike from the $i$-th presynaptic neuron has arrived and is therefore able to contribute to the membrane potential of the postsynaptic neuron. Its behavior is defined as

\begin{equation}
\theta(x) = \begin{cases}
1,&{\text{if}}\ x\geq0 \\ 
{0,}&{\text{otherwise.}} 
\end{cases}
\label{eq:theta}
\end{equation}

In conventional SNNs, an output spike is generated when the membrane potential crosses a predefined threshold from below. If the membrane potential does not reach the threshold, the neuron remains silent. The threshold is commonly normalized to 1. In AT-SNN, the threshold is also set to 1, but the firing mechanism is different from the conventional rise-to-threshold rule. Specifically, AT-SNN adopts a decay-crossing firing rule. Under this rule, each arriving presynaptic spike instantaneously increases the membrane potential according to its synaptic weight, and the membrane potential then decays over time. Assuming the $j$-th postsynaptic neuron fires successfully, the output spike time is denoted by $t_{out}^j$. From \eqref{eq:MembraneVoltage}, $t_{out}^j$ can be described by

\begin{equation}
V_{th} = \sum_{i\in C}w_{i,j}e^{-(t_{out}^j-t_i)}
\label{eq:tout1}
\end{equation}

\noindent where $V_{th}$ is the threshold value. Therefore,

\begin{equation}
e^{t_{out}^j} = \frac{\sum_{i\in C}w_{i,j}e^{t_i}}{V_{th}}.
\label{eq:tout2}
\end{equation}

In \eqref{eq:tout1} and \eqref{eq:tout2}, $V_{th}$ denotes the firing threshold. Since the threshold is set to 1 in this work, the division by $V_{th}$ can be omitted in the following derivation. The set $C$ denotes the causal set of valid presynaptic spikes. Specifically, $C$ contains the indices of presynaptic neurons that successfully generate output spikes and therefore can contribute to the membrane potential of the current postsynaptic neuron:

\begin{equation}
C=\{i \mid t_i < \infty, i=1,2,\ldots,N\}.
\label{eq:causalset}
\end{equation}

\begin{figure*}[htbp]
\centering
\centerline{\includegraphics[scale=0.11]{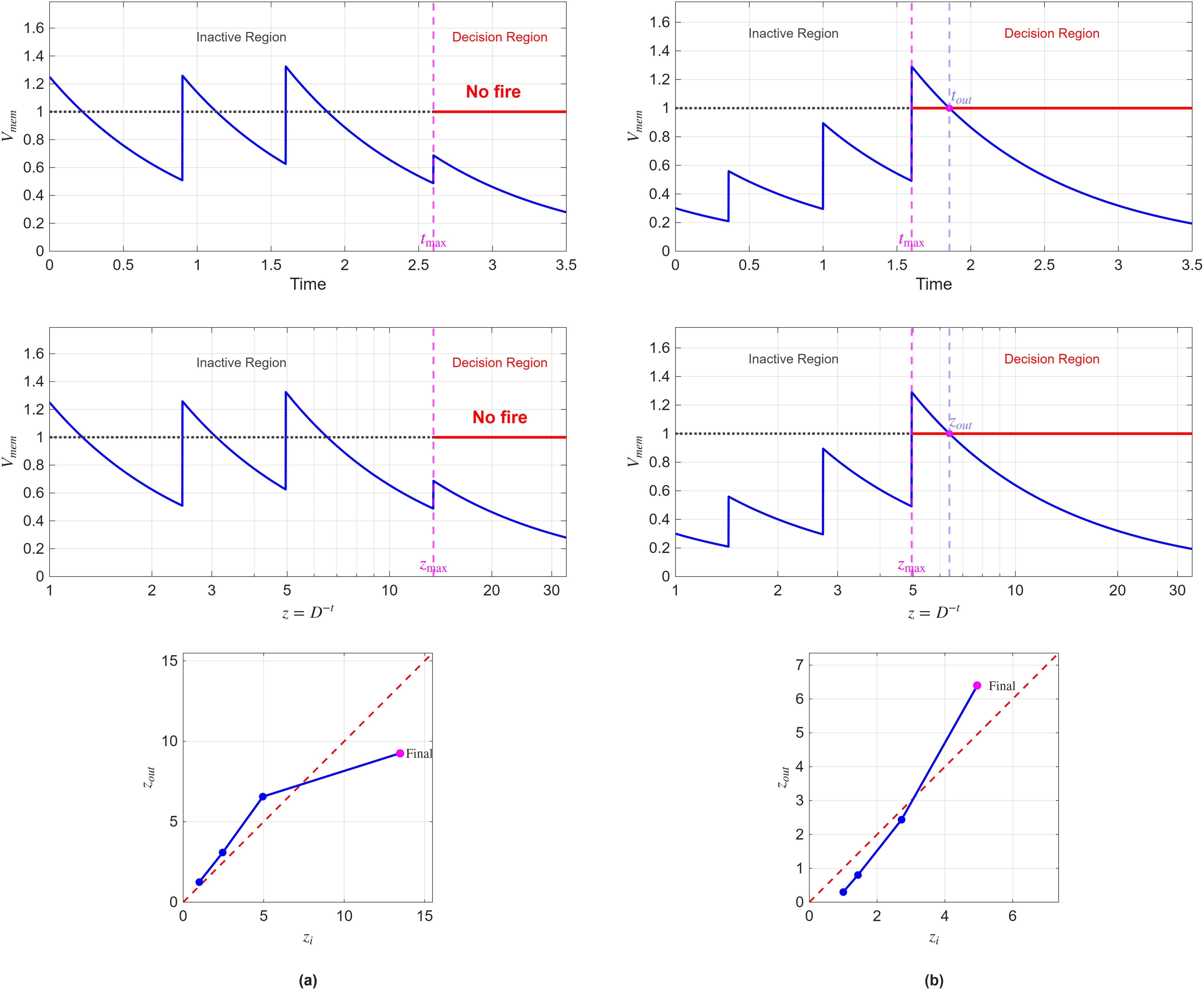}}
\caption{Illustration of the proposed AT-SNN neuron model and its firing mechanism.
(a) A no-fire example.
(b) A firing example.
In each example, the neuron receives four input spikes from the previous layer, and the membrane potential is updated according to the corresponding synaptic weights.
The top row shows the membrane potential response in the time domain, while the middle row shows the same response in the z-domain, where $z=D^{-t}$ and $D$ is set to $e^{-1}$.
The threshold is divided into an inactive region and a decision region by the latest valid input spike, indicating that the firing decision is made only after all valid presynaptic spikes have been received.
The bottom row shows the accumulated $z_{out}$ value after each input spike is received.
The red dashed line represents the firing boundary determined by the threshold condition.
Only when the last received spike makes the final $z_{out}$ exceed this boundary can the neuron generate an output spike at the corresponding $z_{out}$ or $t_{out}$ and transmit it to the next layer; otherwise, the neuron remains in the no-fire state.}
\label{fig:neuronexamples}

\centering
\end{figure*}

\noindent Here, $t_i<\infty$ indicates that the $i$-th presynaptic neuron generates a valid spike, while $t_i=\infty$ represents a no-fire state. Therefore, only the spikes associated with neurons in $C$ are included in the calculation of $t_{out}^j$.

In \eqref{eq:NeuronModel}, the synaptic time constant $\tau_{syn}$, which controls the decay behavior of the neuron model, is initially set to 1. To provide a more general formulation, a decay factor $D$ is introduced, where $0<D<1$. In this case, the exponential decay term can be rewritten using $D$, and \eqref{eq:tout2} can be reformulated as

\begin{equation}
D^{-t_{out}^j}=\sum_{i\in C}w_{i,j}D^{-t_i}.
\label{eq:Dequation}
\end{equation}

To further simplify the formulation and reduce the computational complexity, the spike-time relationship in \eqref{eq:Dequation} is expressed using a transformed spike-time representation. In this work, this representation is referred to as the z-domain, where each spike time is mapped as $z=D^{-t}$. The candidate z-domain response of the $j$-th neuron is first computed as

\begin{equation}
z_{out}^j=\sum_{i\in C}w_{i,j}z_i.
\label{eq:Zout}
\end{equation}

An optional reference neuron can be introduced to provide a trainable offset analogous to the bias term in a conventional ANN. The reference neuron emits a fixed spike at $t_r=0$, corresponding to a constant z-domain value $z_r=D^{-t_r}=1$. When the reference neuron is employed, the z-domain response of the $j$-th postsynaptic neuron is expressed as

\begin{equation}
z_{out}^j
=
\sum_{i\in C}w_{i,j}z_i
+
w_{ref}^jz_r,
\label{eq:Zout_ref}
\end{equation}

\noindent where $w_{\mathrm{ref}}^j$ is the trainable connection weight from the reference neuron to the $j$-th postsynaptic neuron. Since $z_r=1$, the additional term is mathematically equivalent to a trainable bias and allows the z-domain response to be shifted independently of the propagated presynaptic spikes. The reference neuron is optional and can be omitted when a bias-free configuration is desired.

The raw response $z_{out}^j$ is then evaluated by a temporal firing condition, where a neuron emits a valid output only when $z_{out}^j$ is greater than or equal to the maximum valid input z-domain value. Therefore, the output of the $j$-th neuron is defined as

\begin{equation}
\bar{z}_{out}^j=
\begin{cases}
z_{out}^j, & \text{if } z_{out}^j\geq\max\limits_{i\in C}z_i,\\
\infty, & \text{otherwise.}
\end{cases}
\label{eq:Zoutandinf}
\end{equation}

\noindent Although the no-fire state is theoretically represented by $\bar{z}_{out}^j=\infty$, it is replaced by a maximum positive number in software implementation to avoid invalid numerical computation.

Fig.~\ref{fig:neuronexamples}(a) illustrates a no-fire case with four presynaptic input spikes. Although the first three input spikes raise the membrane potential above the threshold, the firing state is not evaluated until all valid presynaptic spikes have been received. After the last input spike arrives, the final z-domain response fails to satisfy the firing condition, and the postsynaptic neuron remains silent. In contrast, Fig.~\ref{fig:neuronexamples}(b) shows a firing case, where the last input spike makes the final response satisfy the firing condition, allowing the postsynaptic neuron to generate an output spike according to \eqref{eq:Zout}. This behavior is similar to the ReLU activation function in ANNs, since only valid responses are propagated to the next layer, while the remaining responses are suppressed as no-fire states.

Although \eqref{eq:Zout} has a weighted summation form for a given causal set, the AT-SNN neuron does not behave as a fixed linear unit. The causal set $C$ can vary for different input samples because only presynaptic neurons with valid spikes are included in the computation. Moreover, even with the same causal set, the firing result still depends on the temporal distribution of the input spikes. When the input spikes are separated by large temporal intervals, the accumulated response may fail to exceed the maximum valid input z-domain value, causing the neuron to remain silent. Therefore, the input-dependent causal set and decay-based firing condition jointly introduce nonlinear behavior into AT-SNN.

For hidden layers, layer-wise normalization is further applied to all valid outputs to prevent the z-domain values from increasing excessively as the network depth increases. Since invalid outputs have already been assigned to the no-fire state in \eqref{eq:Zoutandinf}, the normalization is only performed on the set of valid postsynaptic neurons. The normalized output of the $j$-th hidden neuron is defined as

\begin{equation}
z_{out,norm}^j=
\dfrac{\bar{z}_{out}^j}{\min\limits_{k\in \mathcal{F}}\bar{z}_{out}^k},
\quad j\in\mathcal{F},
\label{eq:Zoutnorm}
\end{equation}

\noindent where $\mathcal{F}$ denotes the set of postsynaptic neurons in the current hidden layer that satisfy the firing condition. For neurons not included in $\mathcal{F}$, the output remains in the no-fire state. The normalized outputs are used as the input z-domain values of the next layer. In the time domain, this normalization is equivalent to shifting all valid output spikes in the same layer forward by the same amount, so that the earliest valid spike occurs at time zero while the relative temporal differences are preserved.

For the output layer, the same temporal firing condition is applied, but layer-wise normalization is not used. The valid raw output z-domain values are directly used for classification through a softmax function. Since a smaller z-domain value corresponds to an earlier output spike, the class probability is computed as

\begin{equation}
P_j=\frac{\exp(-z_{out}^{L,j})}{\sum_{k=1}^{M}\exp(-z_{out}^{L,k})},
\label{eq:softmax}
\end{equation}

\noindent where $M$ is the number of output classes and $L$ denotes the output-layer index. The predicted class is determined by the largest softmax probability. Since maximizing $P_j$ is equivalent to minimizing $z_{out}^{L,j}$, the predicted class corresponds to the output neuron that emits the earliest spike. Therefore, during inference, the classification decision can be made as soon as the first valid output spike is generated, without waiting for the remaining output neurons to fire.

\subsection{Training}

Similar to conventional ANNs, AT-SNN is trained using backpropagation. However, the forward and backward processes of AT-SNN are formulated in the z-domain. Based on the ANN-like weighted propagation rule in the z-domain, the gradients of trainable weights can be derived and propagated layer by layer. The training objective consists of three components: the cross-entropy loss for classification, the no-fire penalty cost for promoting effective spike propagation, and the L2 regularization term for constraining the weight magnitude. The overall loss function is defined as 

\begin{equation}
\mathcal{L}
=
\mathcal{L}_{CE}
+
\lambda_{NF}\mathcal{L}_{NF}
+
\lambda_{L2}\mathcal{L}_{L2}.
\label{eq:total_loss}
\end{equation}

\noindent Here, $\mathcal{L}_{CE}$ is the cross-entropy loss used for classification, $\mathcal{L}_{NF}$ is the proposed no-fire penalty cost, and $\mathcal{L}_{L2}$ is the L2 regularization term. The coefficients $\lambda_{NF}$ and $\lambda_{L2}$ are used to adjust the relative contributions of the no-fire penalty cost and the L2 regularization term, respectively. 

The no-fire penalty cost is introduced to reduce no-fire behavior across all layers by encouraging neurons that fail to generate valid spikes to increase their effective responses in subsequent updates. The no-fire penalty cost can be defined as

\begin{equation}
\mathcal{L}_{NF}
=
-
\sum_{l=1}^{L}
\alpha_l
\sum_{j=1}^{N_l}
\mathbb{I}\left(\bar{z}_{out,j}^{(l)}=\infty\right)
\sum_{i=1}^{N_{l-1}} w_{i,j}^{(l)},
\label{eq:nf_cost}
\end{equation}

\noindent where $\mathbb{I}(\cdot)$ is the indicator function, which equals 1 when the condition inside the parentheses is true and 0 otherwise. Therefore, $\mathbb{I}\left(\bar{z}_{out,j}^{(l)}=\infty\right)$ indicates whether the $j$-th neuron in the $l$-th layer is in the no-fire state. The term $w_{i,j}^{(l)}$ denotes the synaptic weight from the $i$-th presynaptic neuron in layer $l-1$ to the $j$-th postsynaptic neuron in layer $l$. Thus, the no-fire penalty cost is applied only to the incoming weights of neurons that fail to generate valid output spikes. The coefficient $\alpha_l$ is a layer-dependent scaling factor used to control the strength of the no-fire penalty in different layers. In this work, $\alpha_l$ is determined according to the number of presynaptic neurons $N_{l-1}$ connected to the $l$-th layer. Specifically, a larger number of presynaptic neurons leads to a smaller $\alpha_l$. This setting prevents excessive weight increments when a neuron with a large fan-in fails to fire, thereby reducing the risk that the no-fire compensation term disrupts the gradient-based optimization process. Therefore, $\alpha_l$ can be defined as

\begin{equation}
\alpha_l=\frac{1}{N_{l-1}}.
\label{eq:alpha_l}
\end{equation}

For neurons that successfully generate valid output spikes, the gradients are calculated based on the z-domain weighted propagation in \eqref{eq:Zout} and \eqref{eq:Zoutandinf}. The partial derivatives with respect to the synaptic weight and the input z-domain value are given by
\begin{equation}
\frac{\partial \bar{z}_{out}^j}{\partial w_{i,j}}
=
\begin{cases}
z_i, & \text{if } z_{out}^j\geq\max\limits_{i\in C}z_i\ and\quad i\in C,\\
0, & \text{otherwise.}
\end{cases}
\label{eq:dzout_dw}
\end{equation}
and
\begin{equation}
\frac{\partial \bar{z}_{out}^j}{\partial z_i}
=
\begin{cases}
w_{i,j}, & \text{if } z_{out}^j\geq\max\limits_{i\in C}z_i\ and\quad i\in C,\\
0, & \text{otherwise.}
\end{cases}
\label{eq:dzout_dz}
\end{equation}

\noindent These two derivatives are used for weight update and layer-wise error propagation during backpropagation, respectively.

For layer-wise normalization, the denominator in \eqref{eq:Zoutnorm} is determined by the valid outputs of the current forward pass and may vary across samples and layers. However, during backpropagation, this term is detached from the gradient calculation and is used only as a forward-dependent scaling factor. This approximation avoids the additional neuron-wise coupling introduced by the minimum operation and keeps the gradient computation simple.

With the above approximation, the gradients can be propagated through the z-domain weighted structure while keeping the normalization term detached from the backward calculation. After the gradient of the total loss with respect to each synaptic weight is obtained, the weight is updated by gradient descent as

\begin{equation}
w_{i,j}
\leftarrow
w_{i,j}
-
\eta
\frac{\partial \mathcal{L}}{\partial w_{i,j}},
\label{eq:weight_update}
\end{equation}

\noindent where $\eta$ denotes the learning rate, and $\partial \mathcal{L}/\partial w_{i,j}$ is the gradient of the total loss with respect to the synaptic weight $w_{i,j}$.

In practice, a gradient normalization step is applied before the weight update to improve training stability. During training, large z-domain responses may lead to excessively large weight gradients, which can cause unstable updates of the synaptic weights. To address this issue, the Frobenius norm of each gradient matrix is used to monitor its overall magnitude. Specifically, the Frobenius norm is first divided by the number of presynaptic neurons to obtain an average gradient magnitude for the current weight matrix. If this value exceeds a predefined threshold $\tau$, the whole gradient matrix is rescaled proportionally so that its normalized Frobenius magnitude is limited by $\tau$. Otherwise, the gradient matrix is kept unchanged. This normalization reduces the influence of unusually large z-domain responses and helps maintain stable gradient-based training.

\section{Results}

The experimental evaluation is organized into a sequence of studies designed to examine the learning capability, parameter sensitivity, classification performance, activation behavior, and formula-level operator characteristics of the proposed AT-SNN. First, the XOR problem is employed as a controlled task to verify whether the proposed multilayer model can learn a linearly inseparable mapping through direct backpropagation. The evaluation is then extended to MNIST, where an initial reference configuration is established by specifying the network architecture and principal training parameters. Based on this reference configuration, the effects of network architecture, decay factor, and normalized TTFS input spike-time range are separately investigated to analyze the scalability and temporal parameter sensitivity of the proposed model. The two coefficients included in the loss function are subsequently evaluated through controlled ablation studies, and a final comparative configuration is selected based on these analyses. The proposed AT-SNN is then compared with conventional ANNs of the same network scale in terms of classification accuracy and hidden neuron activation rate, where different TTFS input representations and temporal polarity settings are evaluated for AT-SNN. In addition, the classification performance of the proposed AT-SNN is compared with that of representative temporal/TTFS SNN models on both MNIST and Fashion-MNIST, with Fashion-MNIST serving as a more challenging image classification benchmark. Finally, the local dense-layer response and local backward operators of AT-SNN and Mostafa's temporal coding framework~\cite{mostafa2017supervised} are analyzed to evaluate their formula-level operator complexity.

\subsection{Verification on the XOR Task}

The XOR task is employed as a controlled experiment to verify the nonlinear learning capability of the proposed AT-SNN. Based on preliminary trials, a configuration exhibiting rapid and stable convergence is selected as the baseline. The model adopts a $2$-$4$-$2$ network structure, consisting of two input neurons, four hidden neurons, and two output neurons. The binary values 0 and 1 are encoded by input spikes at $t=0$ and $t=e$, respectively. The learning rate is set to $\eta=0.1$, the firing threshold is $V_{\mathrm{th}}=1$, and the temporal decay factor is $D=e^{-1}$. The coefficients of the no-fire penalty and L2 regularization terms are set to $\lambda_{\mathrm{NF}}=0.05$ and $\lambda_{\mathrm{L2}}=0.01$, respectively. The gradient normalization parameter is set to $\tau=10$, and all synaptic weights are initialized from a random distribution over $[0,1/16]$.

\begin{figure}[t]
\centering
\includegraphics[width=\columnwidth]{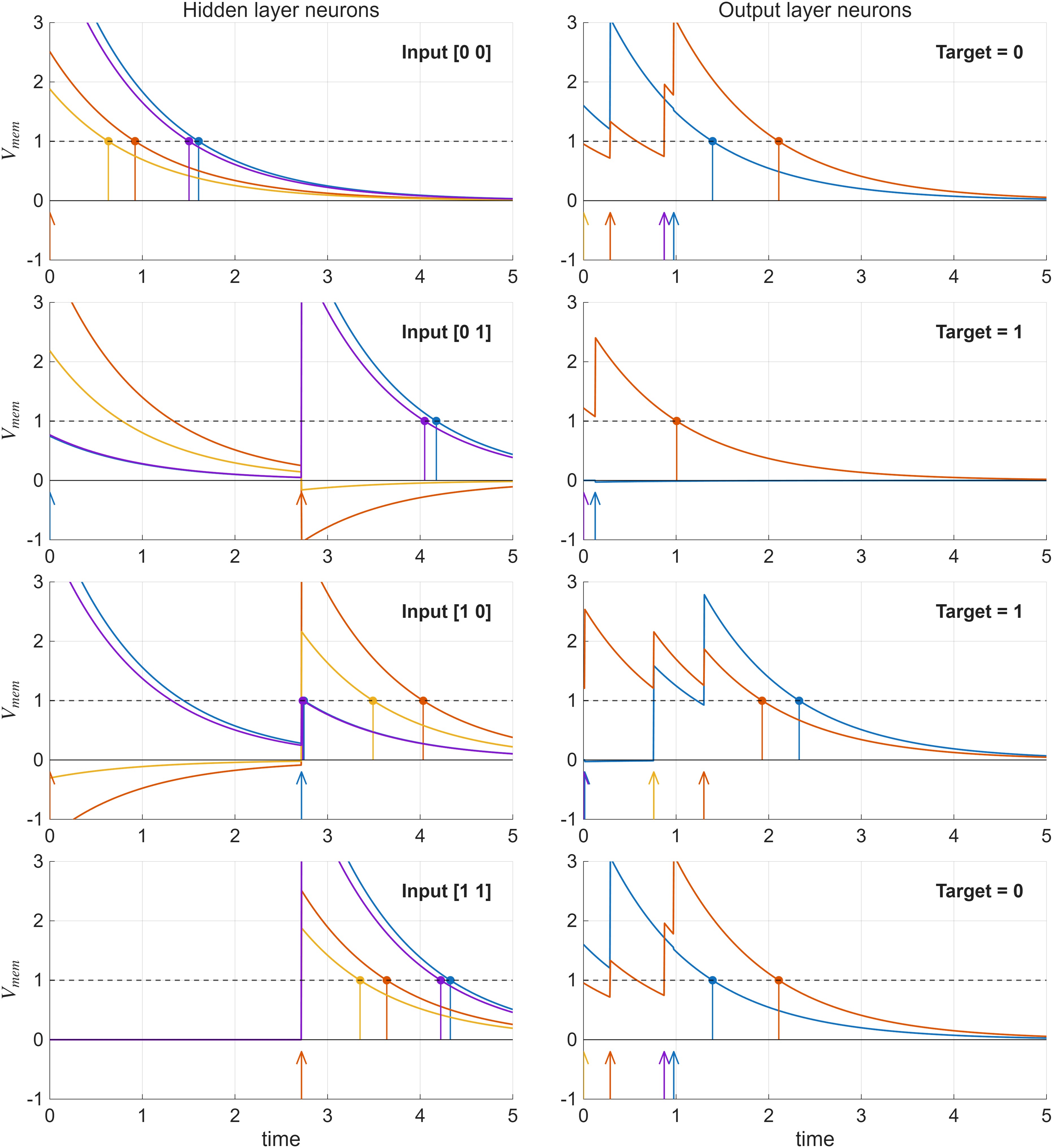}
\caption{Membrane potential responses of the trained $2$-$4$-$2$ AT-SNN on the XOR task with $t(1)=e$ and no reference neuron. From top to bottom, the four rows correspond to the XOR input patterns $[0,0]$, $[0,1]$, $[1,0]$, and $[1,1]$, respectively. The left and right columns show the membrane potential evolution of the hidden layer neurons and output-layer neurons, respectively. In each subplot, upward arrows in the negative region represent the input spike times received by the current layer, while circular markers denote the generated output spikes. The hidden layer output spikes are shifted forward by layer-wise normalization before being propagated to the output layer.}
\label{fig:XOR_examples}
\end{figure}

Fig.~\ref{fig:XOR_examples} presents the membrane-potential responses of the trained AT-SNN for the four XOR input patterns. In the output layer, the blue and orange curves correspond to the neurons representing classes 0 and 1, respectively. For inputs $[0,0]$ and $[1,1]$, the two input spikes occur at the same time within each pattern, and the output layers exhibit similar class-selective response patterns. In both cases, the class-0 neuron generates the earlier output spike, leading to the correct prediction. For input $[0,1]$, only two of the four hidden neurons generate valid spikes, and only the class-1 output neuron fires. Since the classification decision is determined by the earliest valid output spike, the absence of a spike from the class-0 neuron does not prevent the network from producing the correct result. For input $[1,0]$, all four hidden neurons generate valid spikes. Both output neurons subsequently fire, but the class-1 neuron fires earlier and therefore determines the predicted class.

These results demonstrate that the proposed AT-SNN can learn the nonlinear XOR mapping. Although synaptic accumulation is expressed as a weighted summation in the z-domain, the complete network is not equivalent to a linear classifier. The temporal firing condition selectively converts neuronal responses into either valid spikes or no-spike states, resulting in input-dependent hidden layer activation patterns. Together with the hidden layer transformation and layer-wise normalization, this conditional firing mechanism introduces the nonlinearity required to separate the XOR patterns. The correct classification of all four linearly inseparable input patterns therefore provides a basic validation of the nonlinear representation capability of the proposed model.

\subsection{MNIST Experimental Setup and Baseline Configuration}

The MNIST dataset is used to evaluate the classification capability of the proposed AT-SNN on handwritten digit recognition. This dataset contains 70,000 grayscale handwritten digit images with a resolution of $28\times28$, including 60,000 training samples and 10,000 testing samples. In this part, an initial reference configuration is first established for the MNIST experiments. The reference AT-SNN adopts a $784$-$200$-$200$-$10$ network architecture and is trained with a batch size of one. A reference neuron is added to each hidden and output layer as a bias-like input. Each MNIST image is flattened into a 784-dimensional input vector, and each pixel is converted into a single input spike according to its intensity. In the reference setting, each pixel intensity is normalized and linearly mapped to an input spike time within the range $[0,2]$. The firing threshold is set to $V_{\mathrm{th}}=1$, and the decay factor is set to $D=e^{-1}$. The coefficients of the no-fire penalty and L2 regularization terms are set to $\lambda_{\mathrm{NF}}=0.5$ and $\lambda_{\mathrm{L2}}=0.001$, respectively. The threshold $\tau$ used in gradient normalization is set to 10. The initial weights are randomly sampled from a uniform distribution over $[0,1/20]$. The model is trained for 100 epochs. The learning rate is initialized at 0.001 and reduced according to a patience-based schedule during training, with a reduction factor of 10 and a minimum learning rate of $10^{-6}$. To ensure a consistent experimental setting, the training and testing images, as well as their sample order, are kept identical across all AT-SNN experiments in this part. This reference configuration is used for the architecture, decay factor, normalized TTFS input spike-time range, and no-fire penalty studies, while $\lambda_{\mathrm{L2}}$ is further examined and selected in the subsequent L2 ablation study.

\subsection{Effects of Model Design and Training Hyperparameters on MNIST}

Based on the MNIST baseline configuration, this subsection investigates the effects of several model design choices and training hyperparameters on the proposed AT-SNN. Specifically, the network architecture, temporal decay factor $D$, normalized input spike-time range, no-fire penalty coefficient $\lambda_{\mathrm{NF}}$, and L2 regularization coefficient $\lambda_{\mathrm{L2}}$ are examined separately. In each experiment, one factor is varied while the remaining settings are kept unchanged. For each configuration, the model obtained after the scheduled training procedure is evaluated on the test set, and the corresponding accuracy and activation statistics are reported. The purpose of these experiments is not only to report the performance of the reference setting, but also to identify the final configuration used for the subsequent comparative evaluation.

\subsubsection{Effect of Network Architecture}

\begin{table*}[t]
\centering
\caption{Effect of network architecture on the classification performance and hidden-neuron activation behavior of the proposed AT-SNN on MNIST under the initial reference training configuration.}
\label{tab:mnist_architecture}
\resizebox{\textwidth}{!}{
\begin{tabular}{c c c c c c c}
\hline
Network Architecture
& No. of Hidden Neurons
& Train Acc. (\%)
& Test Acc. (\%)
& hidden layer Act. Rate (\%) 
& Overall hidden layer Act. Rate (\%) 
& Avg. Active Hidden Neurons\\
\hline
784-50-50-10    & 100 & 99.23 & 97.64 & $H_1$: 53.05 / $H_2$: 95.60 & 74.32 & 74.32\\
784-100-10      & 100 & 98.83 & 97.26 & $H_1$: 68.28                & 68.28 & 68.28\\
784-100-100-10  & 200 & 99.62 & 97.89 & $H_1$: 49.17 / $H_2$: 97.74 & 73.45 & 146.91\\
784-200-10      & 200 & 98.75 & 97.11 & $H_1$: 77.81                & 77.81 & 155.62\\
784-200-200-10  & 400 & 99.71 & 98.01 & $H_1$: 52.32 / $H_2$: 96.41 & 74.36 & 297.46\\
784-400-10      & 400 & 98.53 & 97.21 & $H_1$: 83.87                & 83.87 & 335.48\\
784-400-400-10  & 800 & 99.64 & 97.92 & $H_1$: 42.76 / $H_2$: 92.54 & 67.65 & 541.22\\
\hline
\end{tabular}
}
\end{table*}

Table~\ref{tab:mnist_architecture} evaluates the effect of network architecture on MNIST under the initial reference training configuration. For the same total number of hidden neurons, the two-hidden-layer architectures consistently achieve higher test accuracy than their one-hidden-layer counterparts. For example, with 400 hidden neurons, the $784$-$200$-$200$-$10$ model achieves $98.01\%$ test accuracy, whereas the $784$-$400$-$10$ model achieves $97.21\%$. Similar trends are observed with 100 and 200 hidden neurons, indicating that distributing neurons across two hidden layers improves the temporal representation capability of AT-SNN.

Among the evaluated architectures, the $784$-$200$-$200$-$10$ model provides the best overall tradeoff. Increasing the two-hidden-layer model from 100 to 400 hidden neurons improves the test accuracy from $97.64\%$ to $98.01\%$, whereas further increasing the network to $784$-$400$-$400$-$10$ does not improve performance and slightly reduces the test accuracy to $97.92\%$. The activation statistics also show that the first hidden layer is more selective than the second hidden layer. In the $784$-$200$-$200$-$10$ model, the activation rates of $H_1$ and $H_2$ are $52.32\%$ and $96.41\%$, respectively. Compared with the one-hidden-layer $784$-$400$-$10$ model, the $784$-$200$-$200$-$10$ model improves the test accuracy by 0.80 percentage points while reducing the average number of active hidden neurons from 335.48 to 297.46. Therefore, this architecture is adopted as the reference configuration for the following experiments.

\begin{figure}[htbp]
\centering
\centerline{\includegraphics[scale=0.078]{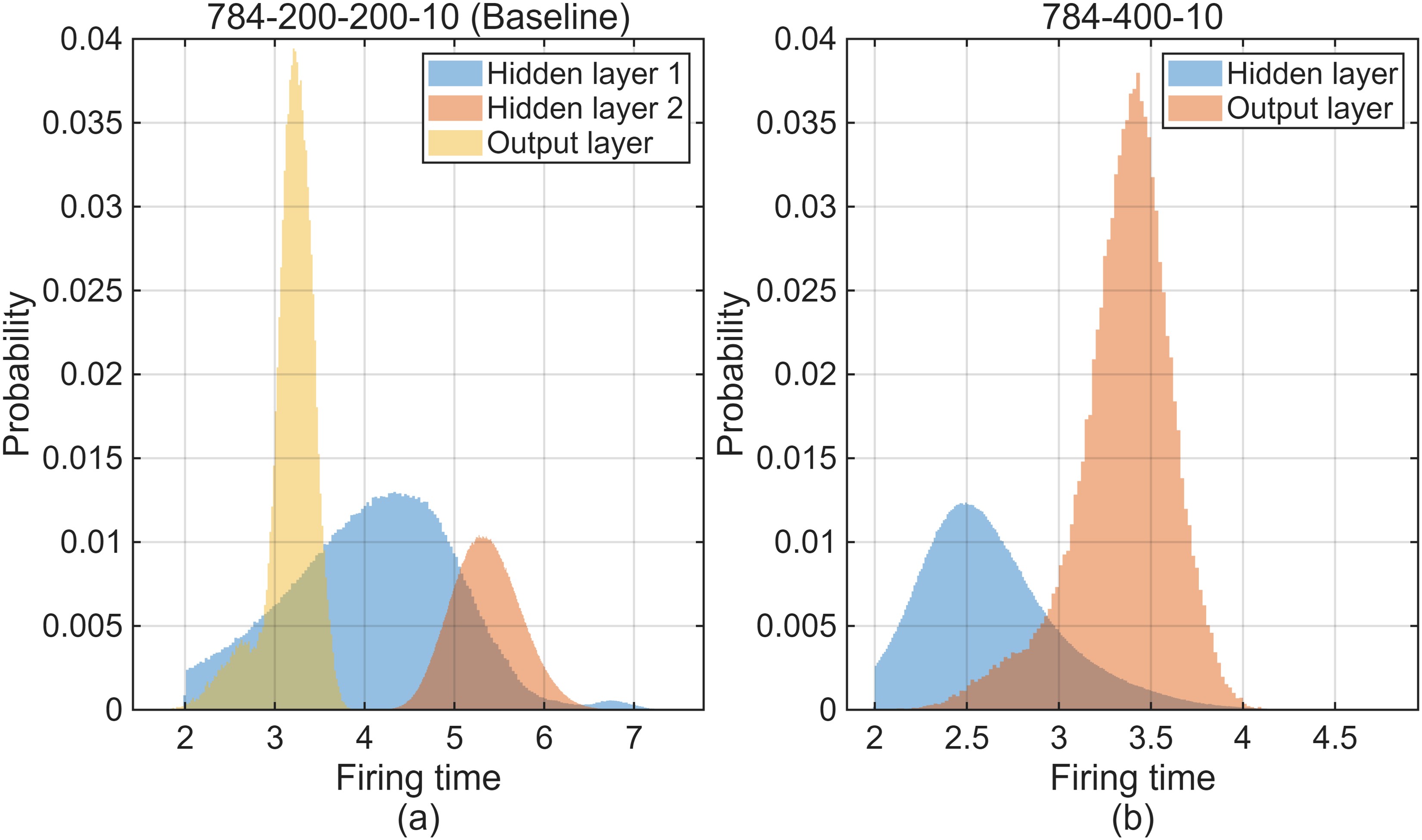}}
\caption{Probability distributions of neuronal firing times for two AT-SNN architectures with 400 hidden neurons on MNIST. (a) Firing-time distributions of the first hidden layer, second hidden layer, and output layer of the $784$-$200$-$200$-$10$ architecture. (b) Firing-time distributions of the hidden layer and output layer of the $784$-$400$-$10$ architecture. For each layer, the distribution includes all valid spikes generated over the test set. Each histogram is normalized independently to represent a probability distribution.}
\label{fig:mnist_activation_firing}
\centering
\end{figure}

Fig.~\ref{fig:mnist_activation_firing} compares the layer-wise firing-time distributions of the $784$-$200$-$200$-$10$ and $784$-$400$-$10$ AT-SNNs, both of which contain 400 hidden neurons. In the $784$-$200$-$200$-$10$ model shown in Fig.~\ref{fig:mnist_activation_firing}(a), the first hidden layer produces spikes over a relatively broad temporal range, whereas the second hidden layer exhibits a more concentrated distribution at later firing times. By contrast, the $784$-$400$-$10$ model in Fig.~\ref{fig:mnist_activation_firing}(b) contains only one hidden layer firing-time distribution before the output layer. This comparison indicates that, under the same hidden-neuron budget, the two-hidden-layer architecture introduces an additional temporal transformation before classification, which is consistent with its higher test accuracy in Table~\ref{tab:mnist_architecture}. Despite the different hidden layer distributions, the output-layer firing times of the two architectures occupy relatively similar temporal ranges, which is related to their identical output-layer formulation, softmax-based training objective, and other parameter settings. Since layer-wise normalization is applied independently at each hidden layer, the absolute firing times across different layers should not be interpreted as the physical propagation latency of the network.

\subsubsection{Effect of the Decay Factor $D$}

\begin{figure}[htbp]
\centering
\centerline{\includegraphics[scale=0.1]{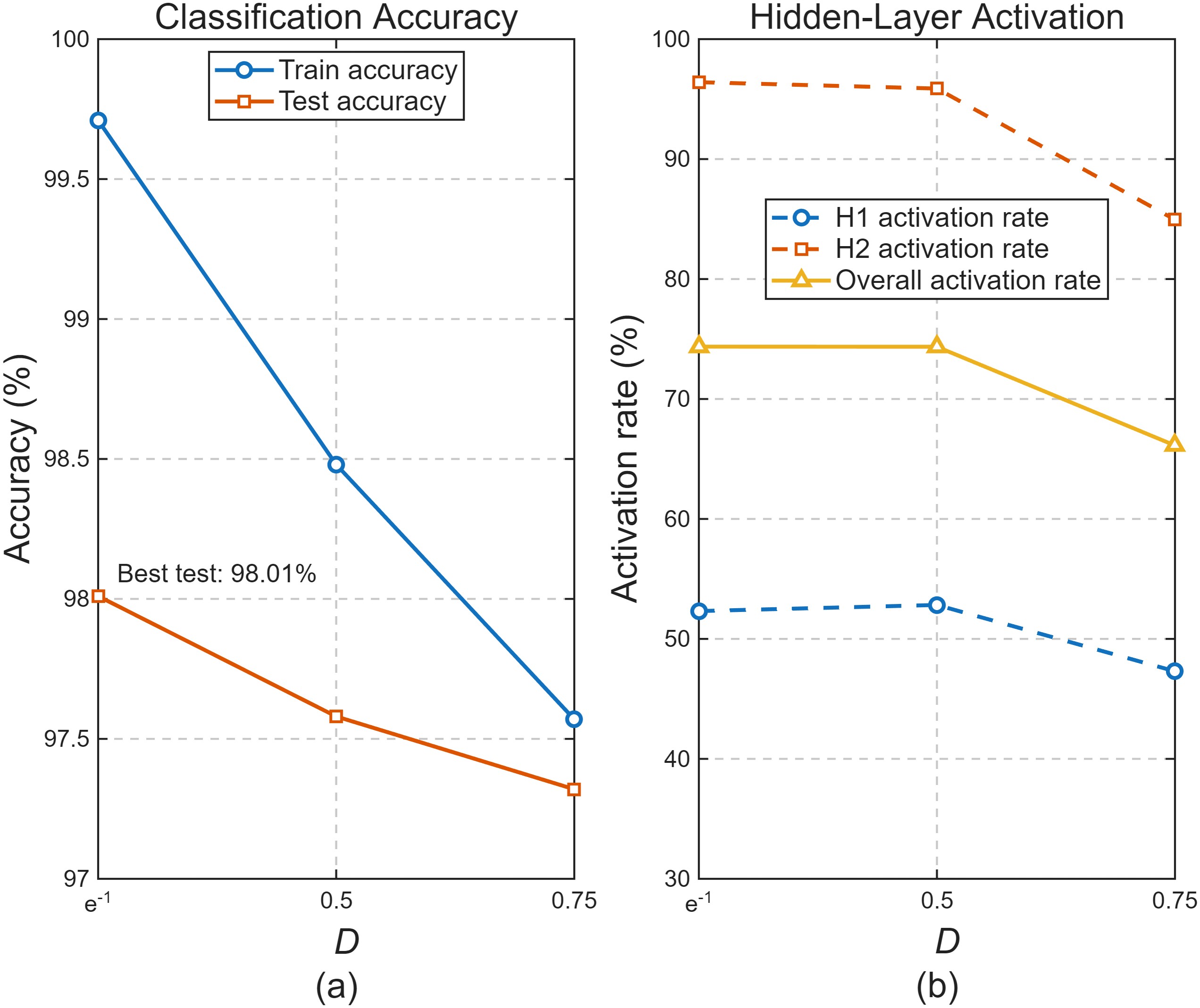}}
\caption{Effect of the decay factor $D$ on the classification accuracy and hidden layer activation behavior of the proposed AT-SNN. (a) Training and test accuracies obtained with different decay factors. (b) Activation rates of the first hidden layer, the second hidden layer, and all hidden neurons under the different decay factors. The result at $D=e^{-1}$ corresponds to the initial reference configuration.}
\label{fig:MNIST_decay_rate}
\centering
\end{figure}

Fig.~\ref{fig:MNIST_decay_rate}(a) shows that the decay factor $D$ has a clear influence on AT-SNN classification performance. Among the evaluated settings, $D=e^{-1}$ achieves the best result, with $99.71\%$ training accuracy and $98.01\%$ test accuracy. Increasing $D$ to $0.5$ and $0.75$ reduces the test accuracy to $97.58\%$ and $97.32\%$, respectively, indicating that a slower temporal decay does not improve performance under the current configuration.

The activation statistics in Fig.~\ref{fig:MNIST_decay_rate}(b) show a consistent trend. The overall hidden-layer activation rate remains similar for $D=e^{-1}$ and $D=0.5$, but drops noticeably when $D=0.75$. This reduction is mainly caused by the lower activation rate of the second hidden layer, which decreases from $96.41\%$ at $D=e^{-1}$ to $84.95\%$ at $D=0.75$. Therefore, $D=e^{-1}$ is retained as the reference decay factor in the following experiments.

\subsubsection{Effect of the Normalized TTFS Input Spike-Time Range}

\begin{figure}[htbp]
\centering
\centerline{\includegraphics[scale=0.09]{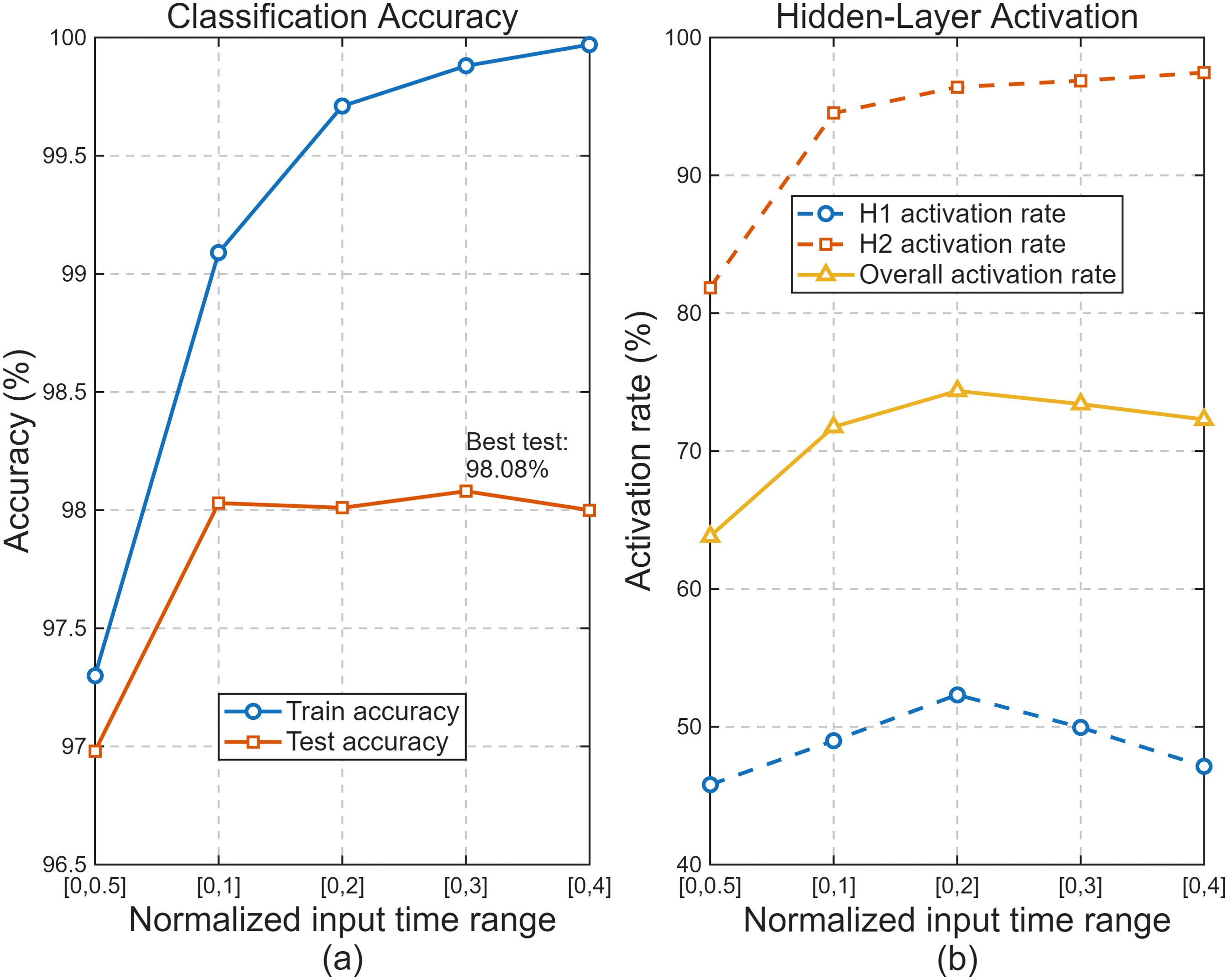}}
\caption{Effect of the normalized TTFS input spike-time range on classification accuracy and hidden layer activation behavior. (a) Training and test accuracies under different input spike-time ranges. (b) Activation rates of the first hidden layer, the second hidden layer, and all hidden neurons. The TTFS input spike-time range $[0,2]$ corresponds to the initial reference configuration.}
\label{fig:MNIST_input_range_rate}
\centering
\end{figure}

Fig.~\ref{fig:MNIST_input_range_rate}(a) shows that the normalized TTFS input spike-time range affects both training and test performance. When the range is compressed to $[0,0.5]$, the model achieves the lowest training and test accuracies, indicating that an excessively narrow temporal input range limits the effective temporal representation. Increasing the range to $[0,1]$ substantially improves the test accuracy, while further enlarging the range to $[0,2]$, $[0,3]$, and $[0,4]$ leads to only minor differences in test performance. Although $[0,3]$ gives the highest observed test accuracy of $98.08\%$, the improvement over the reference range $[0,2]$ is marginal.

The activation statistics in Fig.~\ref{fig:MNIST_input_range_rate}(b) further show that the input range also changes hidden-layer firing behavior. The narrowest range $[0,0.5]$ produces the lowest overall activation rate, suggesting insufficient hidden-neuron participation. For wider ranges, the second hidden layer becomes more active, whereas the first hidden layer remains relatively selective. Since the test accuracies for ranges larger than $[0,1]$ are close, the reference range $[0,2]$ is retained in the following experiments.

\subsubsection{Effect of the No-Fire Penalty Coefficient $\lambda_{\mathrm{NF}}$}

\begin{figure}[htbp]
\centering
\centerline{\includegraphics[scale=0.09]{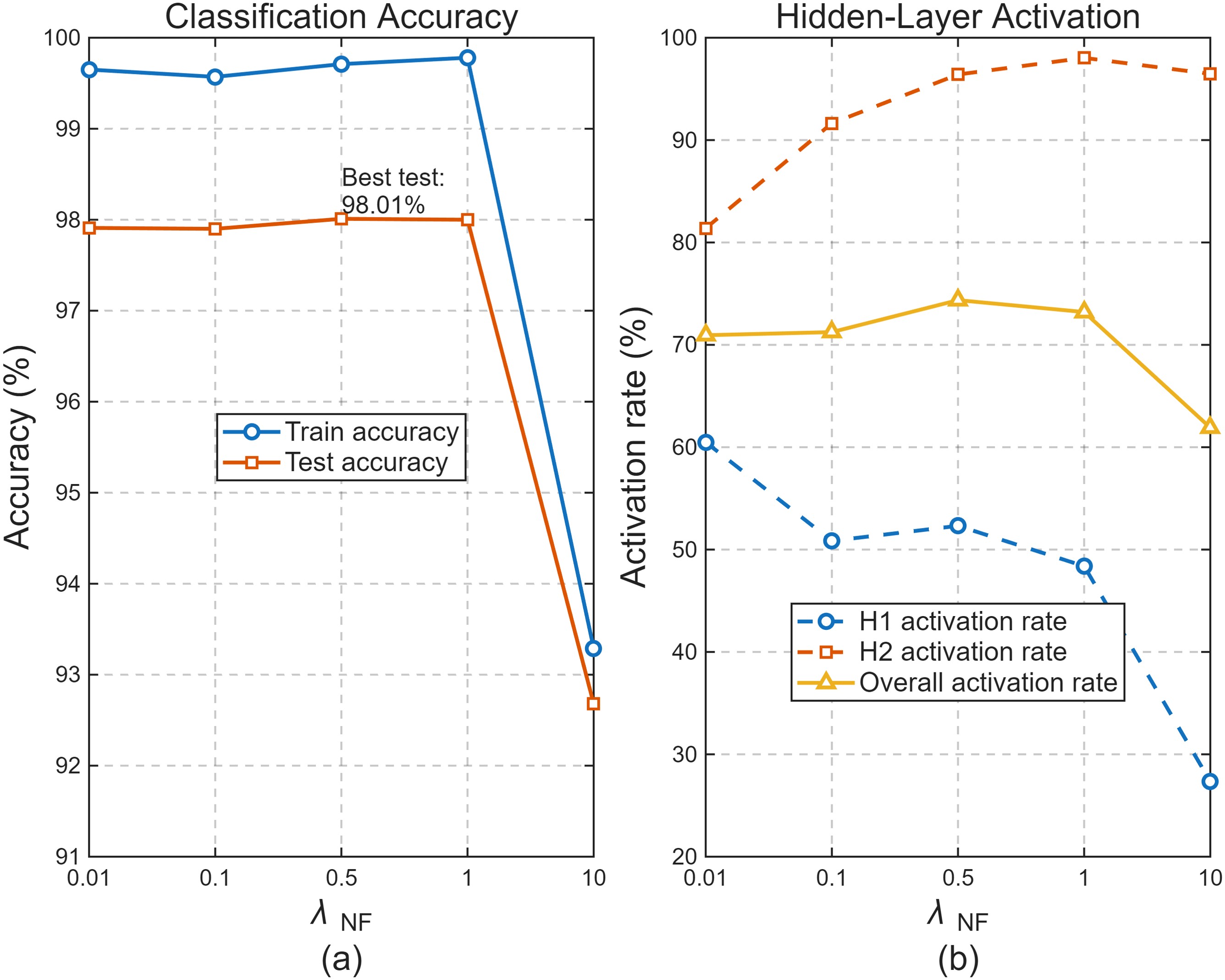}}
\caption{Effect of the no-fire penalty coefficient $\lambda_{\mathrm{NF}}$ on classification accuracy and hidden layer activation behavior. (a) Training and test accuracies under different $\lambda_{\mathrm{NF}}$ values. (b) Activation rates of the first hidden layer, the second hidden layer, and all hidden neurons. The setting $\lambda_{\mathrm{NF}}=0.5$ corresponds to the initial reference configuration.}
\label{fig:MNIST_lambda_NF_rate}
\centering
\end{figure}

Fig.~\ref{fig:MNIST_lambda_NF_rate}(a) shows that AT-SNN is relatively insensitive to $\lambda_{\mathrm{NF}}$ within a moderate range. When $\lambda_{\mathrm{NF}}$ varies from $0.01$ to $1$, the test accuracy remains close to $98\%$, with the best observed result of $98.01\%$ obtained at the reference setting $\lambda_{\mathrm{NF}}=0.5$. In contrast, increasing $\lambda_{\mathrm{NF}}$ to $10$ sharply reduces the training and test accuracies to $93.29\%$ and $92.68\%$, respectively, indicating that an overly strong no-fire penalty can disturb the optimization process.

The activation statistics in Fig.~\ref{fig:MNIST_lambda_NF_rate}(b) show that $\lambda_{\mathrm{NF}}$ changes the layer-wise firing pattern. For $\lambda_{\mathrm{NF}}=0.01$ to $1$, the overall hidden-layer activation rate remains relatively stable, but the layer-wise distribution changes. At $\lambda_{\mathrm{NF}}=0.01$, the lower activation rate of the second hidden layer is compensated by a higher activation rate in the first hidden layer. As $\lambda_{\mathrm{NF}}$ increases, the second hidden layer becomes more active, whereas the first hidden layer becomes more selective. However, at $\lambda_{\mathrm{NF}}=10$, the first-hidden-layer activation rate drops substantially, leading to reduced overall hidden-neuron activity and degraded accuracy. Therefore, $\lambda_{\mathrm{NF}}=0.5$ is retained as the reference setting in the following experiments.

\subsubsection{Effect of the L2 Regularization Coefficient $\lambda_{\mathrm{L2}}$}

\begin{table*}[t]
\centering
\caption{Comparison between the proposed AT-SNN with different TTFS input representations and the conventional ANN baseline on MNIST under the same $784$-$200$-$200$-$10$ architecture. For all AT-SNN settings, the model configuration follows the final comparative configuration, except that the input representation is varied.}
\label{tab:ANN_vs_AT_SNN}
\resizebox{\textwidth}{!}{
\begin{tabular}{c c c c c c c c}
\hline
\textbf{Model} &
\textbf{Input Representation} &
\textbf{Train Acc. (\%)} &
\textbf{Test Acc. (\%)} &
\textbf{$H_1$ Act. (\%)} &
\textbf{$H_2$ Act. (\%)} &
\textbf{Overall Hidden Act. (\%)} &
\textbf{Avg. Active Hidden Neurons} \\
\hline
AT-SNN  & Normalized TTFS       & 100 & 98.15 & 36.97 & 95.17 & 66.07 & 264.29\\
AT-SNN  & Inv. normalized TTFS  & 98.51 & 97.74 & 18.82 & 70.63 & 44.73 & 178.92\\
AT-SNN  & Binary TTFS           & 99.88 & 97.79 & 37.32 & 94.12 & 65.72 & 262.88\\
AT-SNN  & Inv. binary TTFS      & 99.33 & 97.84 & 15.39 & 63.50 & 39.44 & 157.78\\
ANN     & Normalized pixel value & 100 & 98.29 & 57.28 & 74.44 & 65.86 & 263.44\\
\hline
\end{tabular}
}
\end{table*}

\begin{figure}[htbp]
\centering
\centerline{\includegraphics[scale=0.09]{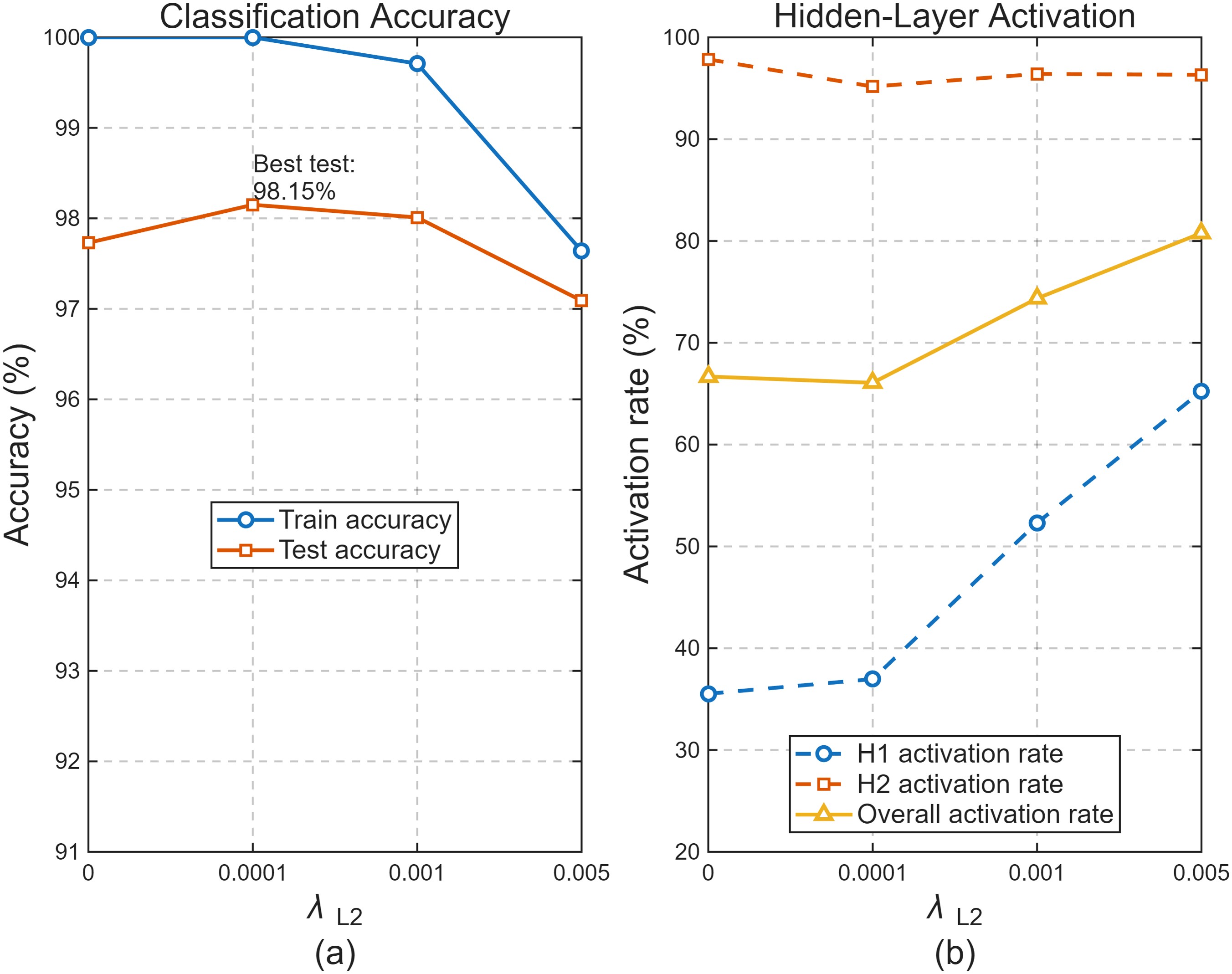}}
\caption{Effect of the L2 regularization coefficient $\lambda_{\mathrm{L2}}$ on classification accuracy and hidden layer activation behavior. (a) Training and test accuracies under different $\lambda_{\mathrm{L2}}$ values. (b) Activation rates of the first hidden layer, the second hidden layer, and all hidden neurons. The setting $\lambda_{\mathrm{L2}}=0.001$ corresponds to the initial reference configuration.}
\label{fig:MNIST_lambda_L2_rate}
\centering
\end{figure}

Fig.~\ref{fig:MNIST_lambda_L2_rate}(a) shows that a small L2 regularization coefficient improves the generalization performance of AT-SNN. Compared with the case without L2 regularization, $\lambda_{\mathrm{L2}}=0.0001$ increases the test accuracy from $97.73\%$ to $98.15\%$, while maintaining $100\%$ training accuracy. The initial reference setting $\lambda_{\mathrm{L2}}=0.001$ gives a comparable test accuracy of $98.01\%$, but a slightly lower training accuracy. When $\lambda_{\mathrm{L2}}$ is further increased to $0.005$, both training and test accuracies decrease, indicating that excessive weight regularization over-constrains the model and weakens its learning capability.

Fig.~\ref{fig:MNIST_lambda_L2_rate}(b) shows that increasing $\lambda_{\mathrm{L2}}$ mainly raises the activation rate of the first hidden layer, while the second hidden layer remains highly active across all tested settings. However, higher hidden-neuron activity does not necessarily improve classification performance. In particular, $\lambda_{\mathrm{L2}}=0.005$ produces the highest overall activation rate but the lowest test accuracy. Therefore, $\lambda_{\mathrm{L2}}=0.0001$ is adopted in the following comparative experiments.

\subsection{Comparative Evaluation on MNIST}

Following the ablation studies, AT-SNN is evaluated under the final comparative configuration using the $784$-$200$-$200$-$10$ architecture, $D=e^{-1}$, $\lambda_{\mathrm{NF}}=0.5$, $\lambda_{\mathrm{L2}}=0.0001$, and gradient normalization threshold $\tau=10$. The normalized TTFS input range is set to $[0,2]$. The proposed model is compared with a conventional ANN baseline under the same architecture and with representative fully connected temporal/TTFS SNNs.

\subsubsection{Comparison With Conventional ANNs}

\begin{table*}[t]
\centering
\caption{Comparison with representative fully connected temporal/TTFS SNNs on MNIST.}
\label{tab:mnist_snn_comparison}
\resizebox{\textwidth}{!}{
\begin{tabular}{c c c c c}
\hline
\textbf{Model} &
\textbf{Neuron Model} &
\textbf{Learning Method} &
\textbf{Architecture} &
\textbf{Test Acc. (\%)} \\
\hline
Mostafa~\cite{mostafa2017supervised} &
Non-leaky IF  &
Temporal backpropagation in $z$-domain &
784-800-10 &
97.20 \\

S4NN~\cite{kheradpisheh2020temporal} &
IF  &
Temporal backpropagation &
784-600-10 &
97.40 \\

BS4NN~\cite{kheradpisheh2022bs4nn} &
IF &
Temporal backpropagation &
784-600-10 &
97.00 \\

Comsa et al.~\cite{comsa2020temporal} &
SRM &
Temporal backpropagation &
784-340-10 &
97.96 \\

Zhang et al.~\cite{zhang2021rectified} &
IF-like &
STDBP &
784-400-10 &
98.10 \\

Zhang et al.~\cite{zhang2021rectified} &
IF-like &
STDBP &
784-800-10 &
98.50 \\

Wunderlich et al.~\cite{wunderlich2021event} &
LIF &
Event-based backpropagation &
784-350-10 &
97.70 \\

Fast \& Deep~\cite{goltz2021fast,bacho2023exploring} &
CuBa LIF &
Temporal backpropagation &
784-800-10 &
97.91\\

\textbf{AT-SNN (This paper)} &
\textbf{LIF-inspired} &
\textbf{Temporal backpropagation in $z$-domain} &

\textbf{784-200-200-10} &
\textbf{98.15} \\
\hline
\end{tabular}
}
\end{table*}

Table~\ref{tab:ANN_vs_AT_SNN} compares AT-SNN with a conventional ANN baseline under the same $784$-$200$-$200$-$10$ architecture. Four TTFS input representations are evaluated for AT-SNN: normalized TTFS, inverse normalized TTFS, binary TTFS, and inverse binary TTFS. For normalized TTFS, the pixel intensity $x\in[0,255]$ is mapped to $t=2x/255$, while the inverse version uses $t=2(255-x)/255$. For binary TTFS, pixels with $x\leq10$ are assigned to $t=0$, whereas pixels with $x>10$ are assigned to $t=2$. The inverse binary TTFS representation reverses this assignment. The ANN baseline uses normalized pixel values in $[0,1]$, ReLU hidden activations, SGD optimization, and the same network architecture. For AT-SNN, an active hidden neuron denotes a neuron that emits a valid spike; for ANN, it denotes a nonzero ReLU output.

The normalized TTFS AT-SNN achieves $98.15\%$ test accuracy, close to the $98.29\%$ obtained by the ANN baseline. Their overall hidden-layer activation rates are also comparable, with $66.07\%$ for AT-SNN and $65.86\%$ for ANN. However, their layer-wise activation patterns differ: AT-SNN activates fewer first-hidden-layer neurons but more second-hidden-layer neurons. Inverting the temporal polarity reduces hidden-neuron activity at the cost of a small accuracy decrease. In particular, the inverse binary TTFS setting activates only $157.78$ hidden neurons on average. Compared with the ANN baseline, it reduces the test accuracy by $0.45$ percentage points, from $98.29\%$ to $97.84\%$, while reducing the average number of active hidden neurons by $105.66$. This result shows that AT-SNN can provide a favorable sparsity-accuracy tradeoff under appropriate temporal input representations.

\subsubsection{Comparison With Representative Temporal SNNs}

Table~\ref{tab:mnist_snn_comparison} compares the proposed AT-SNN with representative fully connected temporal/TTFS SNNs on MNIST. The listed methods mainly rely on spike-time-based information representation and backpropagation-type supervised learning, but differ in their neuron models and spike-time transformation mechanisms. Among these methods, Mostafa's model~\cite{mostafa2017supervised} is methodologically the most closely related to the proposed AT-SNN, as both methods formulate spike-time propagation and learning in the transformed $z$-domain. Compared with Mostafa's $784$-$800$-$10$ network, the proposed AT-SNN achieves a $0.95$ percentage-point improvement in test accuracy while reducing the number of hidden neurons by half. Compared with other earlier temporal SNN models, such as S4NN, BS4NN, and the alpha-function-based SRM model of Comsa et al., the proposed AT-SNN also achieves higher test accuracy. In addition, compared with EventProp and Fast \& Deep, which are based on LIF-type neuron dynamics and exact or event-based temporal gradient computation, AT-SNN provides competitive accuracy with a compact $784$-$200$-$200$-$10$ architecture.

Although the STDBP model with the larger $784$-$800$-$10$ architecture reports the highest accuracy among the listed fully connected temporal SNNs, the proposed AT-SNN achieves comparable performance using $400$ hidden neurons arranged in two hidden layers. In particular, AT-SNN slightly outperforms the $784$-$400$-$10$ STDBP model under a similar hidden-neuron budget. These results indicate that the proposed $z$-domain temporal backpropagation framework can achieve competitive classification performance among fully connected temporal/TTFS SNNs while maintaining a relatively compact network scale.

\subsection{Comparative Evaluation on Fashion-MNIST}

\begin{table*}[t]
\centering
\caption{Comparison with representative fully connected temporal/TTFS SNNs on Fashion-MNIST. The reported accuracies correspond to the best reported test accuracies under the listed fully connected architectures.}
\label{tab:fashion_mnist_snn_comparison}
\resizebox{\textwidth}{!}{
\begin{tabular}{c c c c c}
\hline
\textbf{Model} &
\textbf{Neuron Model} &
\textbf{Learning Method} &
\textbf{Architecture} &
\textbf{Test Acc. (\%)} \\
\hline

S4NN~\cite{kheradpisheh2020temporal} &
IF  &
Temporal backpropagation &
784-1000-10 &
88.00 \\

BS4NN~\cite{kheradpisheh2022bs4nn} &
IF &
Temporal backpropagation &
784-1000-10 &
87.30 \\

Zhang et al.~\cite{zhang2021rectified} &
IF-like &
STDBP &
784-1000-10 &
88.10 \\

Fast \& Deep~\cite{goltz2021fast,bacho2023exploring} &
CuBa LIF &
Temporal backpropagation &
784-400-400-10 &
88.69\\

\textbf{AT-SNN (This paper)} &
\textbf{LIF-inspired} &
\textbf{Temporal backpropagation in $z$-domain} &

\textbf{784-200-200-10} &
\textbf{88.53} \\
\hline
\end{tabular}
}
\end{table*}

\begin{table*}[t]
\centering
\caption{Formula-level comparison of the local dense-layer response and local backward derivatives between Mostafa's temporal coding framework and the proposed AT-SNN. Here, $K$ denotes the number of presynaptic neurons and $P$ denotes the number of postsynaptic neurons in a fully connected layer. The comparison assumes that all $K$ presynaptic neurons provide valid inputs and all $P$ postsynaptic neurons generate valid output spikes.}
\label{tab:operator_comparison}
\renewcommand{\arraystretch}{1.45}
\setlength{\tabcolsep}{4pt}
\resizebox{\textwidth}{!}{
\begin{tabular}{c c c c c c}
\hline
\textbf{Stage} &
\textbf{Method} &
\textbf{Formula / Operation} &
\textbf{Multiplications} &
\textbf{Additions/Subtractions} &
\textbf{Divisions} \\
\hline

Forward &
Mostafa~\cite{mostafa2017supervised} &
$\displaystyle 
z_{\mathrm{out}}=
\frac{\sum_{i\in C} w_i z_i}{\sum_{i\in C} w_i-1}$
&
$KP$ &
$P(2K-1)$ &
$P$ \\

Forward &
AT-SNN &
$\displaystyle 
z_{\mathrm{out}}=
\sum_{i\in C} w_i z_i$
&
$KP$ &
$P(K-1)$ &
$0$ \\

\hline

Weight gradient &
Mostafa~\cite{mostafa2017supervised} &
$\displaystyle 
\frac{\partial z_{\mathrm{out}}}{\partial w_i}
=
\frac{z_i-z_{\mathrm{out}}}{\sum_{i\in C} w_i-1}$
&
$KP$ &
$KP$ &
$0^{\dagger}$ \\

Weight gradient &
AT-SNN &
$\displaystyle 
\frac{\partial z_{\mathrm{out}}}{\partial w_i}
=
z_i$
&
$0$ &
$0$ &
$0$ \\

\hline

Error propagation &
Mostafa~\cite{mostafa2017supervised} &
$\displaystyle 
\frac{\partial z_{\mathrm{out}}}{\partial z_i}
=
\frac{w_i}{\sum_{i\in C} w_i-1}$
&
$KP$ &
$K(P-1)$ &
$0^{\dagger}$ \\

Error propagation &
AT-SNN &
$\displaystyle 
\frac{\partial z_{\mathrm{out}}}{\partial z_i}
=
w_i$
&
$0$ &
$K(P-1)$ &
$0$ \\

\hline

\textbf{Total} &
\textbf{Mostafa~\cite{mostafa2017supervised}} &
Forward + local backward operations &
$\mathbf{3KP}$ &
$\mathbf{4KP-P-K}$ &
$\mathbf{P}$ \\

\textbf{Total} &
\textbf{AT-SNN} &
Forward + local backward operations &
$\mathbf{KP}$ &
$\mathbf{2KP-P-K}$ &
$\mathbf{0}$ \\

\hline
\end{tabular}
}
\vspace{1mm}
\begin{flushleft}
\footnotesize
$^{\dagger}$For Mostafa's method, the inverse of the shared denominator,
$\left(\sum_{i\in C}w_i-1\right)^{-1}$, is assumed to be obtained in the forward computation and reused in the backward computation.
\end{flushleft}
\end{table*}

Fashion-MNIST is used to further evaluate the applicability of the proposed AT-SNN to a more challenging image classification task. It contains $60{,}000$ training images and $10{,}000$ test images of $28\times 28$ fashion-product images from ten classes. For the Fashion-MNIST experiment, the same $784$-$200$-$200$-$10$ architecture is adopted. The model configuration follows the final selected MNIST setting, including the decay factor $D=e^{-1}$, the no-fire penalty coefficient $\lambda_{\mathrm{NF}}=0.5$, the L2 regularization coefficient $\lambda_{\mathrm{L2}}=0.0001$, the gradient normalization threshold $\tau=10$, the weight-initialization range, the learning-rate schedule, and the overall training procedure. Different from the normalized TTFS setting used in the final MNIST comparative configuration, the Fashion-MNIST inputs are encoded using the inverse binary TTFS representation described earlier. All other settings are kept unchanged.

Table~\ref{tab:fashion_mnist_snn_comparison} compares the proposed AT-SNN with representative fully connected temporal/TTFS SNNs on Fashion-MNIST. The proposed AT-SNN achieves a test accuracy of $88.53\%$ with the compact $784$-$200$-$200$-$10$ architecture. Compared with S4NN, BS4NN, and STDBP, which employ $1000$ hidden neurons, AT-SNN obtains competitive accuracy while using fewer hidden neurons. In addition, the proposed model achieves a comparable result to Fast \& Deep under a smaller hidden-neuron budget. These results indicate that the proposed $z$-domain temporal backpropagation framework can maintain competitive performance on Fashion-MNIST under a fully connected single spike temporal setting.

\subsection{Local Dense-Layer Operator Analysis}

Since AT-SNN is methodologically close to Mostafa's temporal coding framework~\cite{mostafa2017supervised}, this work further compares the arithmetic structures of the two methods at the local dense-layer formula level. Both methods adopt TTFS encoding, represent spike-time propagation in the $z$-domain, and train the network using backpropagation. Therefore, Mostafa's method provides a closely related reference for examining how the proposed decay-crossing formulation changes the local forward response and local backward terms.

Table~\ref{tab:operator_comparison} presents a controlled formula-level comparison for a fully connected layer with $K$ presynaptic neurons and $P$ postsynaptic neurons, assuming that all presynaptic neurons provide valid inputs and all postsynaptic neurons generate valid output spikes. In Mostafa's formulation, the forward response contains a weighted summation in the numerator, a weight summation in the denominator, and one division for each postsynaptic neuron. In contrast, AT-SNN computes the raw $z$-domain response as a direct weighted summation, removing the denominator-related weight summation and division from the local forward response.

The difference is also reflected in the local backward terms. In Mostafa's method, both the weight-gradient and error-propagation terms depend on the denominator $\sum_{i\in C}w_i-1$. Although the inverse of this denominator can be reused after the forward computation, the local derivatives still require denominator-dependent scaling, and the weight-gradient term additionally involves the subtraction $z_i-z_{\mathrm{out}}$. In AT-SNN, the corresponding local derivatives reduce to $z_i$ and $w_i$, respectively, yielding simpler local derivative expressions.

Overall, under the controlled dense-layer setting in Table~\ref{tab:operator_comparison}, Mostafa's method requires $3KP$ multiplications, $4KP-P-K$ additions/subtractions, and $P$ divisions for the forward response and local backward terms. In comparison, AT-SNN requires $KP$ multiplications, $2KP-P-K$ additions/subtractions, and no divisions. Therefore, AT-SNN uses one third of the local multiplications, approximately half of the local addition/subtraction operations for large $K$ and $P$, and removes the local division operations. This comparison should be interpreted as a formula-level analysis of the local raw response and its local derivatives, rather than a complete runtime operation count. In practical implementation, the total runtime cost also depends on firing activity, causal set construction, firing-condition evaluation, hidden-layer normalization, softmax computation, and implementation-specific scheduling.

\section{Discussion and Conclusion}

This work presents AT-SNN, a directly trainable temporal SNN framework that combines ANN-like weighted propagation with spike generation based on membrane-potential dynamics. The main purpose of AT-SNN is not only to provide another temporal SNN classifier, but also to examine whether single-spike temporal computation can be made more compatible with multilayer direct learning, sparse hidden-neuron activity, and simplified local operators. The XOR task verifies the nonlinear representation capability of the proposed firing formulation, the MNIST ablation studies examine the sensitivity of learning and activation behavior to key model parameters, and the comparisons on MNIST and Fashion-MNIST show competitive performance among fully connected temporal/TTFS SNNs. Together with the ANN baseline comparison and formula-level operator analysis, these results suggest that AT-SNN provides an accuracy-sparsity-complexity tradeoff under fully connected single-spike temporal settings.

Unlike many SNN neuron models~\cite{mishra2025fpga,hu2023fast}, where a spike is generated when the membrane potential rises and crosses the threshold from below, AT-SNN evaluates the postsynaptic response after valid presynaptic spikes have been received and generates a valid output spike when the membrane potential decays and crosses the threshold from above. Although this decay-crossing firing rule differs from the common integrate-and-fire formulation, the model still follows the central principle of threshold-based spike generation and maintains a single-spike temporal representation across layers. The transformation to the $z$-domain represents each spike time by a continuous variable, and the local response of a valid postsynaptic neuron can then be computed as a weighted summation of transformed presynaptic spike times. In this formulation, the firing condition determines whether a neuron emits a valid spike, while valid spike-time propagation and the corresponding gradients are computed using continuous $z$-domain variables. Therefore, AT-SNN links ANN-like trainability with membrane-potential-based temporal computation, supporting nonlinear temporal representation, competitive classification performance, and controllable hidden-neuron activity under fully connected single-spike settings.

The single-spike temporal representation adopted by AT-SNN is consistent with the rapid information-processing view of biological neural systems. In fast sensory processing, especially in feedforward visual pathways, informative responses can emerge shortly after stimulus onset, suggesting that downstream decisions may rely on the relative timing of a small number of spikes rather than on long-term firing rates~\cite{hung2005fast,fabre1998rapid,thorpe2001spike}. Following this view, each neuron in AT-SNN emits at most one valid spike for each input sample, so information is represented by spike timing rather than spike count. In addition, the exponential decay of the membrane response can be interpreted as a leak-like temporal forgetting mechanism, where earlier inputs gradually lose influence if they do not contribute effectively to valid spike generation. Therefore, although AT-SNN is not intended to be a detailed biophysical neuron model, its single-spike communication and decaying membrane response retain several behavioral characteristics of biological temporal processing while keeping a tractable form for direct learning.

Input encoding plays an important role in the efficiency-accuracy tradeoff of SNNs. Rate-based coding and multi-spike temporal coding can provide richer input representations by generating multiple spikes over a time window~\cite{lee2016training,bacho2023exploring}. These representations may improve classification accuracy in some cases, but the increased number of spike events can also lead to higher communication cost, computational activity, and energy consumption during inference~\cite{oh2022neuron}. In contrast, TTFS coding represents each input value with at most one spike, which is more suitable for sparse and low-activity temporal computation. AT-SNN follows this single-spike coding principle, and the results in this work show that different TTFS input representations can further affect the hidden-layer firing behavior. In particular, the inverse temporal polarity settings reduce hidden-layer activity while maintaining competitive test accuracy, indicating that temporal input design provides an additional degree of freedom for balancing classification performance and activation sparsity.

In addition to sparsity behavior controlled by temporal input representation, the simplified local formulation of AT-SNN is another important aspect of the proposed design. In temporal SNNs, the mathematical form of the neuron response affects both inference computation and gradient calculation during backpropagation. A more complicated spike-time relation may provide rich neuronal dynamics, but it can also introduce denominator-dependent operations, stronger variable coupling, and less convenient backward propagation. AT-SNN uses a direct weighted summation in the $z$-domain before applying the firing condition, so that the local forward response and local derivatives take a simpler form. Compared with denominator-dependent temporal formulations such as Mostafa's temporal coding framework~\cite{mostafa2017supervised}, this design reduces the formula-level arithmetic burden of the local dense-layer response and makes the local backward expressions easier to compute. Therefore, the value of AT-SNN lies not only in classification performance or sparse activation behavior, but also in providing a temporal learning formulation that is more compatible with multilayer backpropagation and future hardware realization.

Several limitations and future directions remain. First, the present work focuses on fully connected temporal SNNs and evaluates AT-SNN mainly under vectorized image classification settings. However, recent SNN studies have increasingly explored architectures beyond fully connected networks, such as convolutional SNNs~\cite{zhang2021rectified}, residual structures~\cite{sengupta2019going,fang2021deep}, attention-based SNNs~\cite{yao2023attention,zhang2025staa}, and other advanced structures. Extending AT-SNN to these architectures is an important future direction for evaluating its scalability on more challenging visual tasks. Second, although the results demonstrate competitive performance with a compact hidden-neuron budget and controllable hidden-neuron activity, this study reports algorithm-level activation statistics rather than direct hardware measurements. Since inactive neurons and no-fire states may reduce unnecessary spike propagation, the proposed model has potential for event-driven hardware implementation~\cite{li2026system}. Future work will investigate AT-SNN hardware realization, including fixed-point quantization, simplified circuit design, memory access, latency, throughput, power consumption, and the actual number of active neurons under different hardware configurations.

\newpage

\end{document}